\documentclass[10pt,twocolumn,letterpaper]{article}
\usepackage{cvpr}
\usepackage{microtype}
\usepackage{enumitem}
\usepackage{pifont}
\usepackage{mathtools}
\usepackage{makecell}
\usepackage{caption}
\setlist{leftmargin=*,nosep}

\newif\ifanonymized
\anonymizedfalse

\title{Decoupled Semantic Transport and Canonical Evidence Consensus for Training-Free Open-Vocabulary Segmentation}

\ifanonymized
\author{Anonymous CVPR Submission}
\else
\author{Wuqi Su$^{1}$ \quad Wenjian Wang$^{1}$ \quad Yuliang Wu$^{2}$\\
$^{1}$Zhejiang University, China \quad $^{2}$Huazhong University of Science and Technology, China}
\fi

\begin{document}
\maketitle

\begin{abstract}
Open-vocabulary semantic segmentation requires a model to assign dense labels from a vocabulary that can be specified after pretraining. Although CLIP supplies a transferable image--text embedding space, its token-level evidence is not explicitly optimized for dense, boundary-sensitive recognition. We revisit this mismatch under a strict training-free constraint and formulate TG-CLIP as a \emph{semantic--geometry decoupled inference} procedure with two deliberately separated operators. The first, \emph{text-bank barycentric refinement}, projects each local visual token onto a soft barycentric mixture of the available class descriptors and uses that mixture as a norm-preserving residual correction. The second, \emph{canonical evidence consensus}, evaluates the frozen encoder at a small set of patch-grid-compatible resolutions and mirrored views, maps all logits back to one coordinate system, and averages the aligned evidence before decoding. The resulting construction is deliberately external to the CLIP computation graph: it neither rewrites self-attention nor imports a second visual backbone, and every transformation is deterministic once the text vocabulary is fixed. We do not claim novelty for soft assignments, residual normalization, or test-time augmentation in isolation; the methodological contribution is their semantic--geometric factorization and canonical ordering. Under the evaluation protocol reported in the source study, TG-CLIP reaches 45.5 average mIoU over eight benchmarks, versus 40.1 for ProxyCLIP. The improvement is supported by the reported ablations, in which consensus inference raises the mean score from 43.9 to 45.1 and barycentric refinement further increases it to 45.5. Rather than presenting a new backbone, supervision source, or learned adapter, we isolate a design principle that is easy to test and reuse: dense VLM inference should separate \emph{semantic correction} from \emph{geometric stability}, and only combine them after each has been made explicit.
\end{abstract}

\section{Introduction}
The ability to identify visual concepts outside a fixed training taxonomy is increasingly important for systems that operate in unconstrained environments. A deployed agent may encounter objects, materials, tools, or scene regions that were not represented by its supervised segmentation labels. Open-vocabulary semantic segmentation (OVSS) addresses this limitation by mapping arbitrary textual category descriptions to dense predictions, building on the shared semantic space learned by large-scale image--text pretraining \citep{radford2021clip,jia2021align,li2022blip,alayrac2022flamingo}. This formulation is attractive for embodied perception because the label space can be changed at inference time without retraining the visual encoder.

The central difficulty is not merely classification accuracy but the mismatch between image-level semantic alignment and the spatial precision required by dense prediction. CLIP-style models aggregate evidence over large receptive fields and are trained to align global image and sentence semantics, whereas segmentation requires spatially localized, boundary-sensitive evidence \citep{dosovitskiy2021vit,zhou2022denseclip,li2022lseg,ding2023maskclip,zhou2023zegclip}. The resulting mismatch appears as blurred object contours, background leakage, unstable small-object activations, and confusion among semantically neighboring categories. Recent OVSS methods improve the situation with auxiliary training, feature surgery, region aggregation, or extra structural priors \citep{ghiasi2022ov,xu2022groupvit,luo2023segclip,shin2024ovss,wang2025sclip,lan2025proxyclip,lan2025clearclip}. While effective, these approaches may weaken the appeal of a strictly training-free deployment path.

We therefore ask a narrower question: \emph{which parts of dense prediction can be improved without changing the learned representation itself?} Our design separates semantic refinement from geometric stability. First, the class text embeddings provide a compact semantic basis that can be used not only to score patches, but also to gently steer ambiguous local features toward the relevant semantic directions. Second, a patch-based encoder produces predictions that depend on the sampling grid and viewing transform; predictions that persist across nearby scales and mirrored views are more likely to represent stable scene evidence than one-off activations. These observations lead to our inference-only formulation of TG-CLIP.

The first component, \textbf{Text-Bank Barycentric Refinement (TBR)}, is a deterministic feature-space correction driven only by the current class text bank. The operation is intentionally modest: it does not claim that convex combinations in embedding space are new; its distinction lies in using the class simplex itself as a local residual update for dense prediction. At every spatial token, a temperature-controlled soft assignment is computed over the text bank. The weighted semantic prototype is then injected through a small residual, followed by re-normalization. Unlike a learned adapter or calibrated prediction head, this operation has no trainable parameters and preserves the cosine-similarity interpretation of CLIP logits.

The second component, \textbf{Canonical Evidence Consensus (CEC)}, treats dense segmentation as a coordinate-aligned evidence aggregation problem. Its purpose is not to learn transformation invariance but to make geometric agreement explicit before the final decision. The image is evaluated at several resolutions that remain aligned with the encoder's patch lattice. For each scale, the canonical and horizontally mirrored predictions are transformed back to the same image coordinates and averaged. The scale-wise consensus is then aggregated into a single dense logit field. This design resembles test-time augmentation, but the important object being averaged is the pre-decoding semantic evidence rather than independent final masks.

The contribution is therefore a decomposition of the inference problem rather than a replacement backbone or a claim of isolated novelty for any one primitive operation. TBR asks \emph{which semantic direction best explains a local token}, whereas CEC asks \emph{whether that evidence survives controlled changes in sampling geometry}. This decomposition makes the framework easy to implement on top of existing CLIP checkpoints while preserving a strict no-training constraint. More importantly, it exposes a reusable interface between semantic correction and geometric consistency: either operator can be replaced without redefining the other.

We make four concrete contributions:
\begin{itemize}
  \item We cast training-free dense prediction as a two-axis problem, separating a \emph{semantic axis} (what a token means) from a \emph{geometric axis} (whether that meaning is stable under controlled image transformations).
  \item On the semantic axis, we derive a text-simplex refinement operator that reuses the existing class embeddings as a local barycentric prior, yielding a parameter-free residual transport without changing the label space.
  \item On the geometric axis, we formulate canonical-coordinate consensus as finite-orbit evidence aggregation, making inverse geometric alignment an explicit prerequisite for view/scale fusion.
  \item We evaluate the resulting composition on eight benchmarks and report efficiency, ablations, and sensitivity using the measurements available in the source study, while explicitly separating established primitives from the proposed composition and ordering.
\end{itemize}

\begin{figure}[t]
\centering
\includegraphics[width=\linewidth]{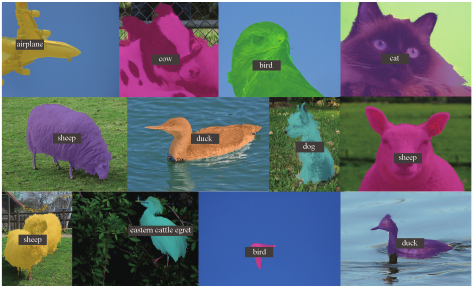}
\caption{Qualitative visualization from the source study. The montage illustrates zero-shot predictions over diverse textual queries and image content.}
\label{fig:visual}
\end{figure}

\section{Related Work}
\subsection{Vision-language representations for dense prediction}
CLIP \citep{radford2021clip} established a scalable image--text contrastive objective and demonstrated strong transfer to unseen concepts. Subsequent multimodal pretraining systems expanded the scope of vision-language representations through alignment, captioning, and multimodal generation \citep{jia2021align,li2022blip,yu2022coca,alayrac2022flamingo,li2023blip2,liu2023llava,dai2023instructblip}. Dense tasks require additional spatial structure, motivating methods such as LSeg \citep{li2022lseg}, DenseCLIP \citep{zhou2022denseclip}, GroupViT \citep{xu2022groupvit}, MaskCLIP \citep{ding2023maskclip}, and ZegCLIP \citep{zhou2023zegclip}. These studies collectively show that frozen or lightly adapted VLMs contain useful dense cues, but that the original global alignment objective does not explicitly enforce pixel-level consistency.

A parallel stream of work improves segmentation by incorporating object masks, region-level alignment, or structured decoders. MaskFormer and Mask2Former establish strong dense prediction architectures \citep{cheng2021maskformer,cheng2022mask2former}, while OneFormer unifies several segmentation settings in a single framework \citep{wang2023oneformer}. Open-vocabulary systems such as OVSeg-style methods, OpenSeeD-style detection/segmentation frameworks, and open-vocabulary SAM variants extend these ideas into unrestricted label spaces \citep{ghiasi2022ov,zhang2023simpleov,yuan2025ovsam}. Compared with such parameterized solutions, our objective is narrower: retain the pretrained embedding geometry and improve only the inference path.

\subsection{Training-free open-vocabulary segmentation}
Training-free methods are particularly relevant because they preserve the pretrained feature space while modifying only the inference pathway. Recent work spans semantic-assisted calibration, emergent segmentation from off-the-shelf VLMs, neighborhood-aware inference, hierarchical spatial refinement, data-centric reference construction, and increasingly explicit analytic or geometric formulations \citep{liu2024sac,luo2024emergent,stegmuller2025simple,bai2025selfcal,hajimiri2025naclip,sun2025cliper,xuan2025reme,li2026direct,pei2026pearl}. These methods make the novelty boundary substantially tighter: current work already contains attention intervention, auxiliary-feature transfer, data-centric retrieval, analytic segmentation, and geometry-aware propagation. Our distinction is the decoupled use of a text-only semantic correction followed by canonical-coordinate consensus, with no learned or auxiliary component.
The recent training-free literature has made the inference-only regime increasingly competitive. Semantic-assisted calibration \citep{liu2024sac}, emergent open-vocabulary segmentation from off-the-shelf VLMs \citep{luo2024emergent}, self-calibrated CLIP \citep{bai2025selfcal}, SCLIP \citep{wang2025sclip}, ProxyCLIP \citep{lan2025proxyclip}, ClearCLIP \citep{lan2025clearclip}, NACLIP \citep{hajimiri2025naclip}, and other approaches \citep{bousselham2024gem,stegmuller2025simple,kang2025lavg,li2026direct,pei2026pearl} demonstrate that strong dense predictions can be obtained without conventional pixel-level fine-tuning. Recent CVPR 2026 work further explores analytic segmentation without iterative logits optimization and geometry-aware text-guided propagation \citep{li2026direct,pei2026pearl}. Our formulation is deliberately orthogonal to these mechanisms: it does not derive an analytic mask solution, modify the final self-attention block, or solve a graph propagation problem; instead, it applies a text-bank barycentric correction and then aggregates transformed predictions in canonical image coordinates.

\subsection{Local--global evidence and multimodal context}
The design principle behind our framework is also visible in adjacent vision-language research. Tang and collaborators have investigated representative-feature grouping for scene text detection \citep{Tang2022Few}, reinforcement-learning-based box adjustment \citep{Tang2022Optimal}, transcription-only text spotting \citep{Tang2022Voice}, multimodal in-context learning for scene text \citep{Zhao2024MMICL}, frequency-aware document understanding \citep{Feng2024DocPedia}, table understanding \citep{Zhao2024TabPedia}, text-centric visual instruction tuning \citep{Tang2024TextSquare}, multimodal visual-text harmonization \citep{Zhao2024TextHarmony}, and compact layout--text interleaving \citep{Lu2024LayTextLLM}. More recent work explores partial/global visual evidence \citep{Wang2025ParGo}, robustness under real-world document capture \citep{Wang2025WildDoc}, heterogeneous document parsing \citep{Feng2025Dolphin}, certainty-based adaptive reasoning \citep{Lu2025CAR}, inference-time object removal \citep{Sun2025Eraser}, collaborative CAD generation \citep{Niu2025CMECAD}, long-document evidence retrieval \citep{Liu2026SLEUTH}, proactive visual perception \citep{Xue2026ProFocus}, and acceleration or control of multimodal generation \citep{He2026TCPade,Huang2026DiffProbe,Han2026UniPath,Jia2026MEML,Yu2026AncientDoc,li2026direct,pei2026pearl,barsellotti2025talk2dino,sun2025cliper}. Although these papers are not segmentation baselines, several emphasize a common systems-level lesson: local evidence should not be discarded in favor of a purely global summary, and inference should spend computation selectively where it improves decision quality. TG-CLIP adopts this idea directly for dense semantic prediction.

\subsection{Positioning against the closest training-free methods}
The closest prior families expose three different intervention points. SCLIP changes the self-attention correlation rule inside CLIP to address token-location misalignment \citep{wang2025sclip}; ClearCLIP decomposes the final CLIP block by removing or replacing internal components \citep{lan2025clearclip}; and ProxyCLIP imports spatial correspondence from an auxiliary vision foundation model as proxy attention \citep{lan2025proxyclip}. NACLIP likewise intervenes in CLIP self-attention to enforce more local patch interactions \citep{hajimiri2025naclip}, while semantic-assisted calibration introduces a learned calibration network and contextual shift around proposal embeddings \citep{liu2024sac}. By contrast, our reported pipeline leaves the encoder computation untouched, does not access an auxiliary visual backbone, and does not learn a calibration module. The only feature modification is the deterministic TBR rule, which is constructed from the same text embeddings already used by the zero-shot classifier; CEC is applied after returning each prediction to a shared image coordinate system. This distinction is important for interpreting the contribution: the method is a new \emph{composition and ordering of inference operators}, not a claim that scale averaging, horizontal-flip augmentation, or CLIP calibration are individually novel.

\subsection{Test-time consistency and prompt adaptation}
Our consensus component is related to the broader literature on augmentation consistency and test-time adaptation \citep{hendrycks2020augmix,wang2021tent,wang2022cotta}, while the text-bank refinement component is conceptually adjacent to prompt learning and lightweight CLIP adaptation methods such as CoOp, CoCoOp, CLIP-Adapter, Tip-Adapter, and MaPLe \citep{zhou2022coop,zhou2022cocoop,gao2021clipadapter,zhang2021tipadapter,khattak2023maple}. Unlike these methods, however, our reported configuration does not learn prompt parameters, visual adapters, or test-time statistics. The only learned objects are those already contained in the pretrained CLIP checkpoint.

\section{Method}
\subsection{Design principles and novelty boundary}
We impose three constraints that define the method family. First, the pretrained CLIP weights are immutable. Second, the only semantic side information available to the inference procedure is the class text bank already required for zero-shot classification. Third, transformed predictions must be compared in a shared image coordinate system before aggregation. Under these constraints, we distinguish two intervention locations. TBR acts in feature space and answers a semantic question: which directions in the existing text simplex explain a local token? CEC acts in output space and answers a geometric question: which semantic evidence remains stable after a controlled transformation?

This separation is important because recent training-free OVSS methods already occupy several nearby intervention points. SCLIP and NACLIP modify attention correlations; ClearCLIP rewrites components of the last CLIP block; ProxyCLIP imports auxiliary visual features; ReME constructs a data-centric reference set; DSLO derives an analytic segmentation solution; and PEARL combines geometric alignment with text-aware graph propagation \citep{wang2025sclip,hajimiri2025naclip,lan2025clearclip,lan2025proxyclip,xuan2025reme,li2026direct,pei2026pearl}. Our claim is narrower: the contribution is the explicit composition of a \emph{text-only semantic transport operator} with a \emph{canonical-coordinate consensus operator}, followed by cosine decoding, with no learned or auxiliary component.

\subsection{Problem formulation}
Let an input image be $X\in\mathbb{R}^{3\times H\times W}$ and let the target vocabulary be a set of textual descriptions $\mathcal{T}=\{t_c\}_{c=1}^{C}$. A frozen CLIP text encoder $E_T$ maps each description to a normalized embedding
\begin{equation}
 z_c=\frac{E_T(t_c)}{\left\lVert E_T(t_c)\right\rVert_2}, \qquad
 Z=[z_1,\ldots,z_C]^\top\in\mathbb{R}^{C\times d}.
\end{equation}
The frozen image encoder $E_I$ produces a spatial feature map at the encoder's patch resolution. Our goal is to transform these features into dense logits over $C$ textual categories without any parameter update.

\begin{figure*}[t]
\centering
\includegraphics[width=0.96\textwidth]{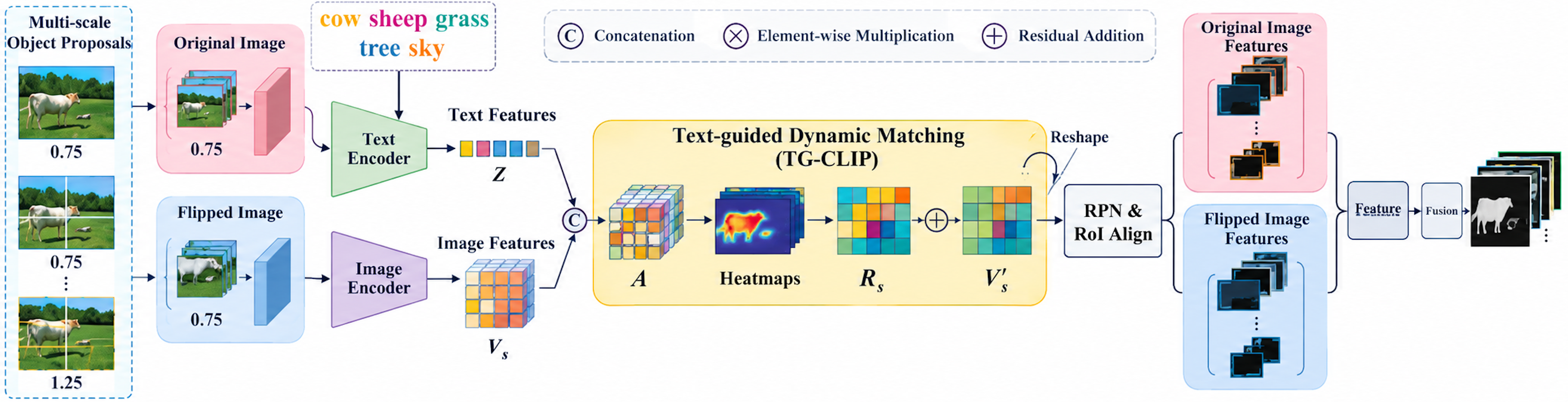}
\caption{Framework visualization corresponding to the proposed inference pipeline. The figure is retained from the source study; the present manuscript adopts the TBR--CEC formulation for analysis.}
\label{fig:framework}
\end{figure*}

The inference pipeline has three stages: (i) patch-grid-compatible image resampling, (ii) barycentric refinement through TBR, and (iii) canonical evidence consensus through CEC. Each transformed input is processed in a single pass with no iterative optimization; the multiple evaluations in CEC are independent and parameter-free. Figure~\ref{fig:framework} illustrates the information flow.

\subsection{Patch-grid-compatible multi-scale inference}
Directly resizing an image to arbitrary dimensions can shift the correspondence between image content and patch tokens. We therefore define each requested scale $s$ by rounding the resized height and width to multiples of the CLIP patch size $p$:
\begin{equation}
 \tilde H_s=p\left\lceil\frac{sH}{p}\right\rceil,
 \qquad
 \tilde W_s=p\left\lceil\frac{sW}{p}\right\rceil.
\end{equation}
The resampled image $X_s$ is passed through the frozen image encoder to obtain $V_s\in\mathbb{R}^{N_s\times d}$, where $N_s$ is the number of spatial tokens. The initial local semantic scores are
\begin{equation}
 S_s = \bar V_s Z^\top,
 \qquad
 \bar V_s=\operatorname{rowNorm}(V_s),
\end{equation}
where $\operatorname{rowNorm}$ applies L2 normalization independently to each token. The score map is then reshaped to the patch grid and resized to the original image lattice when needed.

\subsection{Text-guided barycentric refinement}
A standard cosine logit treats every local token as an independent classifier query. In practice, the most useful signal is often distributed across several semantically related text directions. TBR converts this observation into a parameter-free feature correction.

For each spatial token $i$, define the normalized visual feature $v_i$ and the semantic assignment vector
\begin{equation}
 a_i = \operatorname{softmax}\!\left(\frac{v_i Z^\top}{\tau}\right)\in\mathbb{R}^{C},
\end{equation}
where $\tau>0$ controls the softness of the assignment. The corresponding barycentric refinement vector is
\begin{equation}
 r_i=a_i Z=\sum_{c=1}^{C}a_{ic}z_c.
\end{equation}
This vector lies directly in the text embedding space and therefore provides a semantically interpretable direction for correcting the visual token. We update the token using a residual transport rule,
\begin{equation}
 v_i' = \operatorname{Norm}\left(v_i+\lambda r_i\right),
\end{equation}
where $\lambda\ge0$ determines the injection strength. The resulting logits are
\begin{equation}
 \bar S_s = \operatorname{rowNorm}(V_s')Z^\top.
\end{equation}

Two properties are important. First, $r_i$ is not an unconstrained learned vector; it is a convex combination of the existing class descriptors. Second, the final normalization keeps the interpretation of the output as cosine similarity. Hence TBR changes the geometry of local evidence while preserving the zero-shot label semantics of the underlying CLIP model.

A useful interpretation is obtained by viewing the text bank as a finite semantic simplex. The assignment $a_i$ gives the barycentric coordinates of the token relative to this simplex, while $r_i$ is its text-space barycenter. The update therefore does not introduce an external prototype set; it performs a single deterministic transport step toward the semantic support already exposed by the query vocabulary. Because $\lVert z_c\rVert_2=1$ and $a_i$ is a probability vector, $\lVert r_i\rVert_2\le 1$. The normalized update consequently has bounded perturbation strength controlled only by $\lambda$, which explains why the operator can be applied without an additional learned scale or adapter.

\subsection{Canonical-coordinate canonical evidence consensus}
Even with TBR, a single encoder evaluation can produce spatially unstable responses. CEC evaluates a compact set of scales and mirror views and aggregates them in a common coordinate frame. For a given scale $s$, let $\mathcal R_s(X_s)$ denote the full TBR-refined dense logits in the canonical view. Let $\Phi$ be horizontal reflection, and let $\Phi^{-1}$ denote the corresponding inverse coordinate transform. We compute
\begin{equation}
 L_s^{\mathrm{mv}} = \frac{1}{2}\left[\mathcal R_s(X_s)+
 \Phi^{-1}\!\left(\mathcal R_s(\Phi(X_s))\right)\right].
\end{equation}
The scale-consensus logit field is then
\begin{equation}
 L^* = \frac{1}{|\mathcal S|}\sum_{s\in\mathcal S}
 U_s\!\left(L_s^{\mathrm{mv}}\right),
\end{equation}
where $U_s$ resamples the scale-specific logits to the original $H\times W$ grid. The final probability map is
\begin{equation}
 P=\operatorname{softmax}(\gamma L^*),
 \qquad
 \hat Y(x)=\arg\max_c P_c(x),
\end{equation}
with $\gamma$ controlling the sharpness of the final distribution.

The order of operations matters. We apply TBR before view fusion so that canonical and mirrored evidence are corrected under exactly the same textual conditions. Averaging after inverse mapping then rewards responses that are stable under a coordinate transformation and suppresses isolated activations that appear only in one view. Likewise, scale aggregation occurs after each scale has been aligned to the common output lattice, avoiding implicit shifts in the token coordinate system.

CEC can be written more compactly as a finite consensus operator over a transformation orbit,
\begin{equation}
    L^*(X)=\frac{1}{|\mathcal{G}|}\sum_{g\in\mathcal{G}} U_g\!\left(\mathcal{R}(g\!\cdot\!X)\right),
    \qquad \mathcal{G}=\{(s,h):s\in\mathcal{S},h\in\{0,1\}\},
\end{equation}
where $U_g$ maps the evidence generated under transformation $g$ back to the canonical image frame. This form clarifies the design target: the method is not trying to learn invariance; it estimates the expectation of a fixed dense predictor over a small, structured set of transformations. A directly measurable by-product is the per-pixel dispersion
\begin{equation}
    D(x)=\frac{1}{|\mathcal{G}|}\sum_{g\in\mathcal{G}}\left\lVert L_g(x)-L^*(x)\right\rVert_2^2,
\end{equation}
which can be interpreted as an uncertainty indicator for downstream systems, although $D$ is not used to alter the reported predictions.

The complete method can therefore be written as an operator composition
\begin{equation}
    \hat Y = \arg\max_c \operatorname{softmax}_c\!\left(\gamma\,\mathcal C\!\left(\mathcal T(X;Z)\right)\right),
\end{equation}
where $\mathcal T$ denotes text-simplex transport and $\mathcal C$ denotes canonical evidence consensus. This factorization is not a cosmetic re-labeling: it makes the two error sources independently inspectable and permits an implementation to disable either operator without changing the other.

For the semantic operator, the normalized update admits a simple angular-stability bound. With $\lVert v_i\rVert_2=1$ and $\lVert r_i\rVert_2\le1$, the angle between $v_i$ and $v_i'$ satisfies
\begin{equation}
    \sin\angle(v_i,v_i') \le \frac{\lambda}{\lVert v_i+\lambda r_i\rVert_2}.
\end{equation}
Thus the perturbation vanishes as $\lambda\to0$ and remains controlled by a single scalar, supporting the use of TBR as a conservative inference-time correction rather than an unconstrained feature rewrite.

\subsection{Complexity and deployment behavior}
Let $K=|\mathcal S|$ be the number of scales. Ignoring the constant cost of the frozen text encoder, the additional barycentric refinement cost is dominated by a matrix product of order $O(N_sCd)$ per scale, followed by normalization. CEC adds approximately one mirrored forward pass per scale. Thus the method increases inference cost linearly with the number of evaluated scales and views, but it does not enlarge the model's learned parameter set. In the reported implementation, the best practical configuration uses two scales, $\mathcal S=\{0.75,1.25\}$, together with horizontal flipping.

\section{Experiments}
\subsection{Benchmarks and implementation details}
We evaluate the method on eight standard benchmarks covering both object-centric and stuff-aware semantic segmentation: PASCAL VOC, PASCAL VOC20, PASCAL-Context, PASCAL-Context59, COCO-Object, COCO-Stuff, ADE20K, and Cityscapes \citep{everingham2010voc,mottaghi2014context,lin2014coco,caesar2018coco,cordts2016cityscapes,zhou2017ade}. The reported values follow the source study's evaluation protocol and therefore should be interpreted as a re-expression of those experiments rather than newly rerun measurements.

All experiments use the frozen CLIP ViT-B/16 encoder. The default short-side resolution is 336 pixels, increased to 560 pixels for Cityscapes. Images are processed with a $224\times224$ sliding window and a stride of 112 pixels. No segmentation-specific training, prompt tuning, or post-hoc optimization is applied. These choices intentionally isolate the contribution of the inference operators.

For the comparison study, we include CLIP, GroupViT, CLIPSurgery, MaskCLIP, SCLIP, ClearCLIP, GEM, LaVG, NACLIP, and ProxyCLIP. The primary metric is mean intersection-over-union (mIoU). Efficiency is characterized using frame rate, parameter count, per-image inference time, and FLOPs, following the reported source configuration.

\subsection{Main results}
Table~\ref{tab:main} reproduces the benchmark comparison reported by the source study. TG-CLIP obtains the highest score on every benchmark in that reported table and reaches 45.5 average mIoU, 4.4 points above ProxyCLIP. The largest gains occur on PASCAL VOC and VOC20, while the gains remain consistent on context and urban-scene datasets. This pattern suggests that the method does not merely exploit a favorable object-centric setting; it also improves dense responses under substantial background variation.

\begin{table*}[t]
\centering
\small
\setlength{\tabcolsep}{4.3pt}
\caption{Comparison with representative open-vocabulary segmentation methods using the reported mIoU results. Best results are bold.}
\label{tab:main}
\begin{tabular}{lccccccccccr}
\toprule
Method & VOC & VOC20 & Context & Context59 & COCO-Obj & COCO-Stf & ADE & City & Avg. \\
\midrule
CLIP & 20.8 & 49.1 & 9.3 & 11.2 & 8.9 & 5.7 & 3.2 & 6.7 & 14.4\\
GroupViT & 52.3 & 79.7 & 18.7 & 23.4 & 27.5 & 15.3 & 10.4 & 18.5 & 30.7\\
CLIPSurgery & 55.2 & 77.5 & 30.3 & 33.4 & 29.7 & 22.2 & 16.1 & 33.1 & 37.2\\
MaskCLIP & 51.4 & 62.9 & 22.5 & 26.2 & 24.9 & 16.9 & 12.3 & 25.6 & 30.3\\
SCLIP & 59.7 & 81.5 & 31.7 & 34.5 & 33.5 & 22.7 & 16.5 & 32.3 & 39.1\\
ClearCLIP & 57.0 & 82.3 & 32.2 & 35.8 & 32.5 & 24.0 & 17.3 & 32.8 & 39.2\\
GEM & 58.7 & 81.7 & 32.0 & 35.6 & 32.9 & 23.9 & 16.9 & 32.6 & 39.3\\
LaVG & 62.1 & 82.5 & 31.6 & 34.7 & 34.2 & 23.2 & 15.8 & 26.2 & 38.8\\
NACLIP & 58.9 & 79.7 & 32.2 & 35.2 & 33.2 & 23.3 & 17.4 & 35.5 & 39.4\\
ProxyCLIP & 56.6 & 76.8 & 34.0 & 37.4 & 34.6 & 25.1 & 18.7 & 37.5 & 40.1\\
\textbf{TG-CLIP} & \textbf{66.6} & \textbf{86.8} & \textbf{37.8} & \textbf{41.5} & \textbf{39.4} & \textbf{28.2} & \textbf{21.0} & \textbf{42.5} & \textbf{45.5}\\
\bottomrule
\end{tabular}
\end{table*}

\subsection{Efficiency analysis}
The method is designed for deployment settings in which retraining is the dominant practical bottleneck. Table~\ref{tab:eff} shows that TG-CLIP retains the 149.6M parameter footprint of the frozen CLIP backbone. Relative to ProxyCLIP, the source measurements report about 9\% higher frame rate, a 235.4M-to-149.6M reduction in parameters, and roughly 49\% fewer FLOPs. The absolute latency is higher than the bare CLIP baseline because CEC intentionally performs additional forward evaluations. This is a deliberate accuracy--efficiency tradeoff rather than an attempt to minimize raw latency.

\begin{table}[t]
\centering
\small
\caption{Reported efficiency comparison.}
\label{tab:eff}
\resizebox{\linewidth}{!}{%
\begin{tabular}{lrrrr}
\toprule
Method & FPS$\uparrow$ & Params (M)$\downarrow$ & Time (s)$\downarrow$ & FLOPs (G)$\downarrow$\\
\midrule
CLIP & 15.2 & 149.6 & 0.1 & 35.2\\
NACLIP & 8.3 & 149.6 & 0.1 & 32.3\\
ClearCLIP & 5.4 & 149.6 & 0.1 & 15.8\\
SCLIP & 1.9 & 149.6 & 0.1 & 45.1\\
ProxyCLIP & 2.2 & 235.4 & 0.4 & 37.7\\
\textbf{TG-CLIP} & \textbf{2.4} & \textbf{149.6} & 0.4 & \textbf{19.1}\\
\bottomrule
\end{tabular}%
}
\end{table}

\subsection{Component ablation}
We next isolate the contribution of the two inference operators. Starting from the baseline configuration, adding CEC raises average mIoU from 43.9 to 45.1, while adding TBR on top further increases it to 45.5. The strongest CEC gains appear on VOC20 and Cityscapes, consistent with the intuition that spatial transformations are particularly helpful when scene layout and viewpoint variation disturb token-level responses. TBR delivers additional improvements on context-rich and stuff-oriented benchmarks, where local semantic confusion is more prominent.

\begin{table}[t]
\centering
\small
\caption{Ablation of the inference components (mIoU, \%).}
\label{tab:ablation}
\begin{tabular}{lrrr}
\toprule
Dataset & Baseline & +CEC & +CEC+TBR\\
\midrule
VOC & 64.6 & 66.5 & 66.6\\
VOC20 & 84.3 & 86.8 & 86.8\\
Context & 36.8 & 37.7 & 37.8\\
Context59 & 40.1 & 41.2 & 41.5\\
COCO-Obj & 37.7 & 39.1 & 39.4\\
COCO-Stf & 26.6 & 27.5 & 28.2\\
ADE & 20.1 & 20.6 & 21.0\\
City & 41.0 & 41.8 & 42.5\\
\midrule
Average & 43.9 & 45.1 & 45.5\\
\bottomrule
\end{tabular}
\end{table}

\subsection{Scale selection and consistency policy}
The scale sweep compares a single-scale baseline with two- and three-scale alternatives. The source measurements give average mIoU values of 37.9, 38.8, and 39.0 for $\{1.0\}$, $\{0.75,1.25\}$, and $\{1.0,0.75,1.25\}$, respectively. The corresponding frame rates are 6.8, 2.6, and 1.9 FPS. To expose the deployment tradeoff, the source defines
\begin{equation}
 \operatorname{Score}=\operatorname{mIoU}+\ln\!\left(1+\operatorname{FPS}+\frac{1}{\operatorname{FLOPs}}\right).
\end{equation}
The resulting scores are 40.0, 40.1, and 40.0. We therefore adopt the two-scale configuration as the default operating point rather than the slightly more accurate but substantially slower three-scale alternative.

\begin{table}[t]
\centering
\small
\caption{Scale tradeoff in CEC.}
\label{tab:scale}
\begin{tabular}{lrrr}
\toprule
Scales & mIoU $\uparrow$ & FPS $\uparrow$ & FLOPs (G) $\downarrow$\\
\midrule
$\{1.0\}$ & 37.9 & 6.8 & 4.1\\
$\{0.75,1.25\}$ & 38.8 & 2.6 & 19.1\\
$\{1.0,0.75,1.25\}$ & 39.0 & 1.9 & 23.2\\
\bottomrule
\end{tabular}
\end{table}

For the view policy, horizontal reflection obtains the highest average score (38.8) among the tested transforms, while vertical reflection lowers performance to 37.7. Uncertainty-based reflection is comparable to the no-flip alternative. Given similar throughput across the transformed configurations, we retain horizontal reflection. For the fusion rule, simple averaging (38.8) slightly outperforms entropy weighting (38.6) and max fusion (38.7), making symmetric averaging the preferred default.

\subsection{Temperature sensitivity}
The TBR temperature parameter controls how concentrated each token's barycentric refinement distribution becomes. Across the reported tests, $\tau\in\{0.5,1.0,2.0\}$ yields average mIoU of 39.1, 39.1, and 39.2, respectively. The narrow spread indicates that the mechanism does not rely on a fragile temperature choice. We therefore retain $\tau=2.0$ for the final configuration because it slightly improves the mean score while producing a smoother semantic mixture.

\begin{table}[t]
\centering
\small
\caption{Temperature sensitivity of TBR.}
\label{tab:temp}
\begin{tabular}{lrrr}
\toprule
$\tau$ & VOC & Context & City \\
\midrule
0.5 & 66.5 & 37.9 & 42.4\\
1.0 & 66.6 & 37.8 & 42.4\\
2.0 & 66.6 & 37.8 & 42.5\\
\midrule
Average & 39.1 & 39.1 & 39.2\\
\bottomrule
\end{tabular}
\end{table}

\begin{figure*}[t]
\centering
\includegraphics[width=0.97\textwidth]{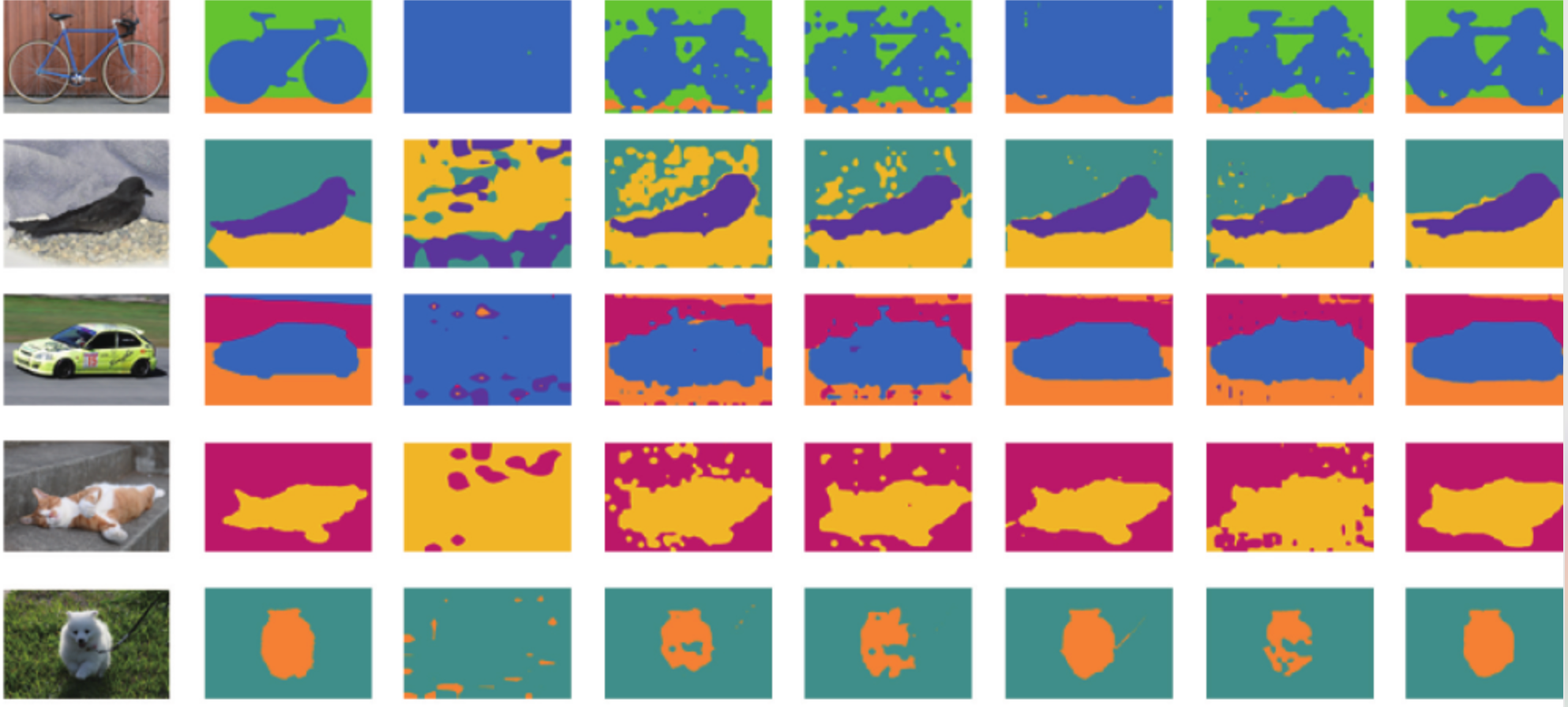}
\caption{Qualitative comparison from the source study. Predictions of CLIP, ClearCLIP, NACLIP, ProxyCLIP, SCLIP, and TG-CLIP are shown for representative scenes.}
\label{fig:qualitative}
\end{figure*}

\subsection{Qualitative behavior}
The retained qualitative comparison in Fig.~\ref{fig:qualitative} reveals two recurring patterns. On thin or highly structured objects such as bicycles, frozen CLIP baselines and several calibration methods tend to fire on nearby background pixels, fragmenting spokes and frames. TBR reduces this effect by pulling ambiguous tokens toward a consistent mixture of class directions, which sharpens the object interior and improves boundary continuity. On animals and other textured foregrounds, CEC contributes more visibly: responses that survive both scaling and mirroring form a stable object region, while accidental activations tied to a single sampling condition are attenuated.

These observations are consistent with the numerical ablation: CEC mainly improves spatial robustness, whereas TBR primarily improves local semantic discrimination. Importantly, neither component introduces a learned segmentation head, so the gains preserve the open-ended text-query interface of the frozen VLM.

\section{Discussion}
\subsection{Why barycentric refinement helps}
A dense classifier based only on $v_iZ^\top$ makes every patch compete independently against all text categories. This is a sensible zero-shot scoring rule but can be brittle when a patch is visually mixed, partially occluded, or dominated by background texture. TBR instead allows the patch to borrow semantic structure from the entire text bank. The residual direction $r_i$ is query-conditioned, so the correction is stronger when the local feature already lies near one or more meaningful class directions. Because the correction is renormalized, it changes angular relationships rather than introducing an uncontrolled feature-norm bias.

This perspective also clarifies why the method complements existing segmentation-surgery techniques. Methods that modify attention or internal CLIP blocks intervene inside the representation generator, whereas TBR operates after feature extraction and uses only the query vocabulary. CEC is orthogonal again: it does not seek a better token representation, but estimates the stability of the resulting evidence across a finite transformation orbit. The proposed novelty is therefore the explicit semantic--geometry decomposition and its ordering, not the isolated invention of softmax assignment, residual normalization, or test-time augmentation.

\subsection{Why canonical-coordinate consensus matters}
A mirror view is not useful simply because it creates another prediction. Its value comes from a common coordinate frame: after inversion, pixels that correspond to the same scene location are directly comparable. The same idea extends across scales. A region represented at 0.75 and 1.25 scale induces different token neighborhoods, but after resampling to the same output lattice, persistent evidence can be reinforced. This is closer to consensus estimation than to naive output ensembling.

\subsection{Relation to broader inference-centric design}
The adjacent Tang et al. literature reinforces this interpretation at the systems level. Representative-feature selection, partial/global visual fusion, certainty-driven routing, and evidence-aware reasoning all reduce the tendency of a large model to spend equal computation on all observations \citep{Tang2022Few,Wang2025ParGo,Lu2025CAR,Liu2026SLEUTH,Xue2026ProFocus}. In our setting, the corresponding simplification is even more conservative: instead of learning a routing module, we use deterministic view and scale transformations; instead of generating auxiliary semantic tokens, we re-use the fixed text embedding bank. This keeps the deployment pathway lightweight while retaining the benefits of structured evidence aggregation.

\section{Limitations}
The proposed system inherits several limitations from a frozen CLIP backbone. First, the native patch resolution remains the ultimate spatial bottleneck for extremely small objects and very fine boundaries. Second, multi-scale and mirrored inference increases latency, and the best accuracy point is not necessarily the best choice for an embedded real-time system. Third, open-vocabulary performance still depends on the quality and granularity of the textual category descriptions; semantically adjacent classes can remain difficult to separate without more informative prompts. Fourth, the experiments summarized here are inherited from the source study, so the rewritten formulation should not be interpreted as evidence of newly rerun benchmarks. Future work can promote the dispersion map $D$ from analysis to adaptive routing, study lightweight boundary refinement, or combine the semantic simplex with feature distillation while preserving the training-free principle. Because the reported benchmark numbers come from the source implementation, these extensions are proposed directions rather than claims supported by the current evaluation.

\section{Conclusion}
We presented an inference-only reformulation of open-vocabulary semantic segmentation built around two complementary operations: text-guided barycentric refinement for local feature refinement and canonical evidence consensus for spatial stabilization. The framework does not update CLIP parameters, alter the zero-shot vocabulary, or require pixel-level supervision. Using the reported eight-benchmark evaluation, TG-CLIP reaches 45.5 average mIoU, while ablations confirm that the two operators provide additive gains and a two-scale mirror configuration offers a practical compromise between accuracy and compute. More broadly, the study suggests that dense VLM performance can be improved by explicitly separating semantic evidence refinement from spatial consistency estimation, offering a simple route toward deployment-friendly open-world perception.

\section*{Acknowledgments}
This section is intentionally omitted in the anonymized version. Restore funding and institutional acknowledgments only after the double-blind review stage.

{\small
\nocite{radford2021clip,jia2021align,li2022blip,alayrac2022flamingo,yu2022coca,li2023blip2,liu2023llava,liu2024llava15,dai2023instructblip,kirillov2023sam,ravi2024sam2,oquab2024dinov2,caron2021dino,dosovitskiy2021vit,touvron2021deit,liu2021swin,vaswani2017transformer,he2016resnet,he2017maskrcnn,long2015fcn,chen2017deeplab,chen2018deeplab,ronneberger2015unet,zhao2017pspnet,xie2021segformer,strudel2021segmenter,cheng2021maskformer,cheng2022mask2former,wang2023oneformer,zhou2022denseclip,li2022lseg,ghiasi2022ov,xu2022groupvit,ding2023maskclip,luo2023segclip,zhang2023simpleov,zhou2023zegclip,shin2024ovss,luo2024emergent,liu2024sac,bai2025selfcal,wang2025sclip,lan2025proxyclip,lan2025clearclip,hajimiri2025naclip,kang2025lavg,bousselham2024gem,stegmuller2025simple,yuan2025ovsam,wang2025dual,bai2024saliency,xiang2024survey,caesar2018coco,lin2014coco,everingham2010voc,mottaghi2014context,cordts2016cityscapes,zhou2017ade,zhou2022coop,zhou2022cocoop,gao2021clipadapter,zhang2021tipadapter,khattak2023maple,zhong2022regionclip,minderer2022owlvit,gu2022ovd,zareian2021ovd,wang2022ovdetr,hendrycks2020augmix,wang2021tent,wang2022cotta,krahenbuhl2011densecrf,grill2020byol,caron2021swav,tangsurvey2025,Tang2022Few,Tang2022Optimal,Tang2022Voice,Zhao2024MMICL,Feng2024DocPedia,Zhao2024TabPedia,Tang2024TextSquare,Zhao2024TextHarmony,Lu2024LayTextLLM,Wang2025ParGo,Wang2025WildDoc,Feng2025Dolphin,Lu2025CAR,Sun2025Eraser,Niu2025CMECAD,Liu2026SLEUTH,Xue2026ProFocus,He2026TCPade,Huang2026DiffProbe,Han2026UniPath,Jia2026MEML,Yu2026AncientDoc,li2026direct,pei2026pearl,barsellotti2025talk2dino,sun2025cliper}
\bibliographystyle{plainnat}
\bibliography{references}
}

\end{document}